\documentclass[10pt,twocolumn,letterpaper]{article}

\usepackage[pagenumbers]{iccv} 

\definecolor{iccvblue}{rgb}{0.21,0.49,0.74}
\usepackage[pagebackref,breaklinks,colorlinks,allcolors=iccvblue]{hyperref}
\usepackage{multirow}

\usepackage{amsmath}
\usepackage{amssymb}
\usepackage{amsthm}
\newtheorem{proposition}{Proposition}
\title{Agree to Trust, Disagree to Diffuse: Few-Shot Industrial Anomaly Detection Based on Multi-View Consensus Equilibrium}

\author{
Rundong Xian \quad
Siqi Wang\thanks{Corresponding author.} \quad
Guangpu Wang \quad
Yuanze Hu \quad
Sha He \quad
Jie Liu\\
National University of Defense Technology\\
{\tt\small xianrundong66@nudt.edu.cn,\ wangsiqi10c@gmail.com}
}

\begin{document}
\maketitle
\begin{abstract}
Few-shot industrial anomaly detection (FS-IAD) aims to identify defects with limited normal reference images. However, existing methods face three limitations: (1) Most of them rely on a single view (i.e., a single FS-IAD paradigm like patch matching), which leads to view-specific detection bias. (2) The few recent methods that consider additional views usually adopt static view fusion (i.e., simple averaging or manually-set weights), which may lead to suboptimal performance. (3) They typically apply a fixed filter for anomaly score smoothing, making it hard to balance false alarm suppression and detection boundary sharpness. In this paper, we unveil a key observation: \textbf{Anomaly maps from multiple views tend to reach consensus on genuine defects, but their false alarms often exhibit high disagreement}. It offers an unsupervised cue for reliable multi-view fusion and score smoothing, motivating us to propose Multi-View Consensus Equilibrium (MVCE), a novel training-free FS-IAD framework that readily overcomes the above limitations. Concretely, MVCE comprises Multi-View Evidence Extraction (MVE) and Agreement-guided Consensus Equilibrium (ACE): MVE extracts multi-view anomaly maps from multiple FS-IAD paradigms, which are normalized to serve as multi-view evidence for ACE. Then, ACE yields each image location's final anomaly score via the \textbf{``agree to trust, disagree to diffuse''} principle: If its scores on multi-view maps enjoy high agreement, those scores can be trusted to determine the final score. Otherwise, its final score is obtained by diffusing neighboring locations' anomaly scores to current location. To this end, ACE unifies agreement-aware multi-view fusion and adaptive smoothing in a strictly convex patch-graph objective, which admits a consensus equilibrium that can readily balance false alarm suppression and detection boundary sharpness. Under 1, 2, and 4-shot settings on MVTec AD, VisA, and MPDD, MVCE consistently achieves state-of-the-art performance, surpassing the strongest baseline by up to 5.8 percentage points in image-level AUROC.
\end{abstract}    
\begin{figure}[t]
    \centering
    \includegraphics[width=\linewidth]{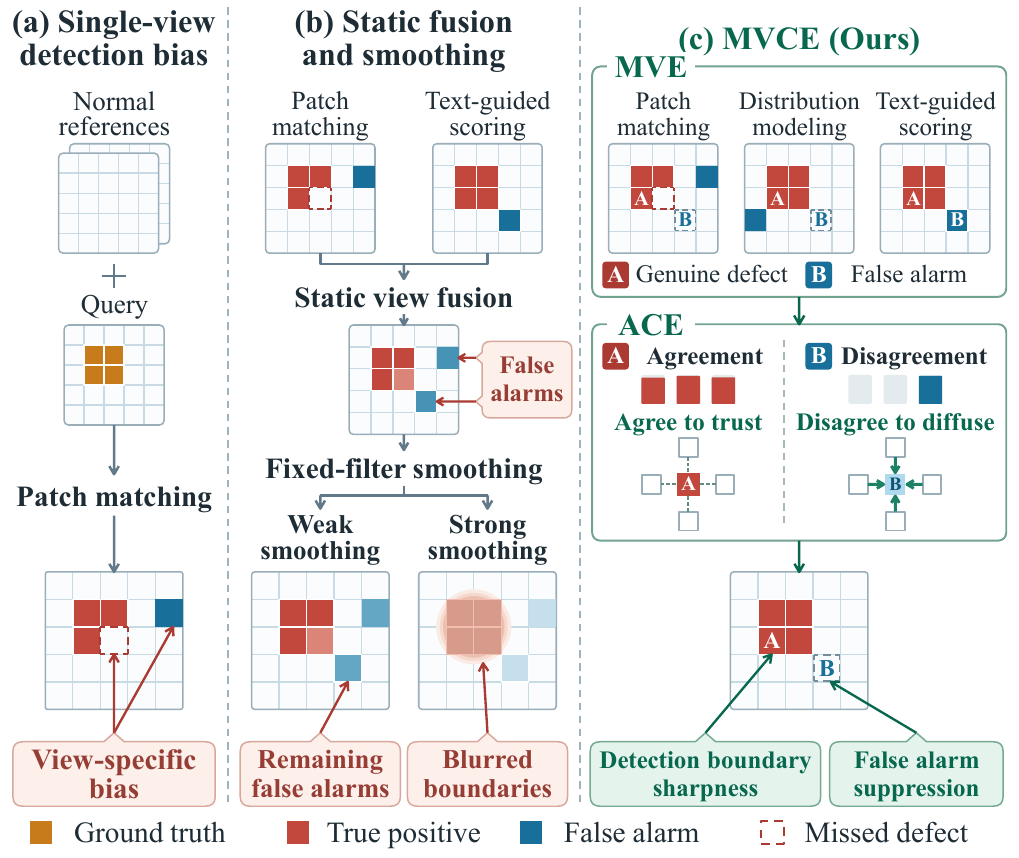}
    \caption{Motivation and overview of MVCE. (a) Single-view detection bias: A single paradigm produces view-specific false alarms and missed defects.
    (b) Static fusion and smoothing: Static fusion retains false alarms, while fixed-filter smoothing either leaves remaining false alarms or blurs detection boundaries.
    (c) MVCE (Ours): MVE extracts multi-view evidence where genuine defects (A) agree across views but false alarms (B) diverge. Following the ``agree to trust, disagree to diffuse'' principle, ACE preserves sharp boundaries at A and suppresses isolated false alarms via neighborhood diffusion at B.}
    \label{fig:motivation}
\end{figure}

\section{Introduction}
\label{sec:intro}

Industrial anomaly detection (IAD) aims to detect and localize manufacturing defects for quality inspection. Due to the rarity and diversity of defective samples, most existing methods rely solely on normal images from the target category~\cite{bergmann2019mvtec,roth2022patchcore,liu2024survey}. However, during rapid production line upgrades or new product introductions, even normal images can be difficult to acquire~\cite{fang2023fastrecon}. This motivates few-shot industrial anomaly detection (FS-IAD)~\cite{huang2022registration,jeong2023winclip}, which spots defects using highly limited normal reference images.

Existing FS-IAD methods can be categorized into multiple anomaly detection paradigms, such as patch matching~\cite{xie2023pushing,damm2025anomalydino}, distribution modeling~\cite{defard2021padim,lendering2026subspacead}, and text-guided scoring~\cite{li2024promptad,lv2025oneforall}. As those paradigms are built upon different underlying principles to detect anomalies, each of them can be regarded as a distinct \textit{view} for FS-IAD, offering its own strengths and weaknesses. However, we notice that current FS-IAD methods suffer from three major limitations (illustrated in Fig.~\ref{fig:motivation}): \textit{(1) Single-view detection bias.} Most existing methods rely primarily on a single view, leaving them susceptible to view-specific bias.
For example, when the patch matching paradigm is used, an unseen intra-class normal variation (e.g., natural texture change) on the leather surface often triggers a false alarm, whereas the text-guided scoring remains largely unaffected since the surface is still semantically intact.
\textit{(2) Static view fusion.} Although a few recent FS-IAD methods~\cite{jeong2023winclip,li2024promptad} begin to consider more than one view, they typically adopt static view fusion (e.g., simple averaging or manually set weights) to combine information from different views. However, such static strategies cannot adjust the fusion based on the reliability/confidence of each individual view, which often leads to suboptimal performance~\cite{han2023trusted}.
\textit{(3) Fixed-filter anomaly score smoothing.} Existing methods usually apply a fixed filter (e.g., a Gaussian kernel) for anomaly score smoothing~\cite{defard2021padim,roth2022patchcore,damm2025anomalydino}. Such a fixed filter treats false alarms and genuine defects equally when performing smoothing, which makes it difficult to balance false alarm suppression and detection boundary sharpness: Weak smoothing cannot eliminate isolated false alarms, whereas strong smoothing blurs boundary of detections and small defects~\cite{perona1990scale,bae2023pni}.

The above limitations naturally motivate us to exploit more effective multi-view learning and score smoothing strategies for FS-IAD. Inspired by previous works that point out view disagreement can be regarded as a proxy of uncertainty~\cite{christoudias2008multi,lakshminarayanan2017simple,zheng2026disagreement}, we draw a key observation when evaluating different FS-IAD paradigms/views: \textbf{\textit{When considering anomaly score maps from multiple views, they tend to reach consensus and unanimously show high response on genuine defects, but their false alarms often exhibit high disagreement.}} Such an observation of view agreement provides us with a valuable unsupervised cue for more reliable multi-view fusion and score smoothing. Building on this observation, we propose {Multi-View Consensus Equilibrium (MVCE)}, a training-free FS-IAD framework with two core modules: Multi-View Evidence Extraction (MVE) and Agreement-guided Consensus Equilibrium (ACE). MVE constructs anomaly score maps from several representative views (i.e., FS-IAD paradigms). As these paradigms rely on different detection mechanisms and produce scores on various scales, MVE normalizes each anomaly score map and combines them into comparable \textit{multi-view evidence}. Given this multi-view evidence, ACE computes each patch's anomaly score under an \textit{\textbf{``agree to trust, disagree to diffuse''}} principle: For each image patch, if its corresponding multi-view anomaly scores from the multiple score maps of multi-view evidence enjoy high agreement (i.e., tiny score differences), we trust those anomaly scores and directly let them determine its final anomaly score; Otherwise, we do not trust those scores with high disagreement, and instead determine the final anomaly score by ``diffusing'' neighbor patches' anomaly scores to the current patch, considering the underlying spatial consistency of anomalies~\cite{bergmann2020uninformed}. To implement this principle, ACE unifies agreement-aware fusion and adaptive smoothing in a single strictly convex patch-graph objective, which can efficiently yield a unique consensus equilibrium by running only a few Jacobi iterations. Through this equilibrium, ACE strikes a good balance between detection boundary sharpness and false alarm suppression, which is hard to achieved by classic post-processing based on manually-set fusion weights or fixed smoothing filters.

In summary, our contributions are summarized below:
\begin{itemize}
    \item We unveil a key observation that anomaly maps from multiple views/detection paradigms tend to agree on defects yet diverge on false alarms, and thereby introduce the ``agree to trust, disagree to diffuse'' principle for more reliable multi-view fusion and adaptive smoothing.
    \item We propose MVCE, a training-free FS-IAD framework built on MVE and ACE. MVE extracts multi-view evidence to provide enriched clues for FS-IAD, while ACE exploits the extracted multi-view evidence to enable agreement-aware fusion and adaptive smoothing, which makes it possible to avoid manual view weighting and fixed-filter post-processing.
    \item We evaluate the proposed MVCE across 1-, 2-, and 4-shot settings on MVTec AD~\cite{bergmann2019mvtec}, VisA~\cite{zou2022spot}, and MPDD~\cite{jezek2021deep}, where it consistently achieves state-of-the-art detection performance. In particular, it surpasses the strongest baseline by up to 5.8 percentage points in image-level AUROC and 2 percentage points in AU-PRO.
\end{itemize}
\section{Related Work}
\label{sec:related}

\subsection{Few-Shot Industrial Anomaly Detection}

Existing FS-IAD methods typically fall into three representative detection paradigms: Patch matching, distribution modeling, and text-guided scoring. The patch matching paradigm scores each query patch by comparing it against stored normal patch features, which is often performed by nearest-neighbor search~\cite{cohen2020sub,roth2022patchcore}. To better handle limited normal reference images, recent works further improve patch matching. For example, GraphCore~\cite{xie2023pushing} extracts rotation-invariant patch features, AnomalyDINO~\cite{damm2025anomalydino} combines DINOv2 patch features with PCA-based foreground masking, and ANoCo~\cite{seo2026anoco} scores each patch by how much its feature changes under anchored graph Laplacian optimization. The {distribution modeling} paradigm fits a statistical distribution or subspace for normal features and flags deviating patches as anomalies. For example, PaDiM~\cite{defard2021padim} models normal features at each spatial location with a Gaussian distribution, CFLOW-AD~\cite{gudovskiy2022cflow} estimates how likely each patch is to be normal using conditional normalizing flows, and SubspaceAD~\cite{lendering2026subspacead} scores anomalies via PCA reconstruction errors. The {text-guided scoring} paradigm compares patch features against normal and anomalous text prompts. For example, PromptAD~\cite{li2024promptad} learns prompts using only normal references, IIPAD~\cite{lv2025oneforall} generates instance-specific prompts conditioned on query image features, and KAG-prompt~\cite{tao2025kag} enhances multi-layer visual features through graph-based message passing before aligning them with text prompts. In addition to the three representative paradigms above, recent methods also exploit fine-tuning to learn category-specific features for anomaly scoring: INP-Former~\cite{luo2025inpformer} trains a decoder to reconstruct features using intrinsic normal prototypes extracted from the query image, while FoundAD~\cite{zhai2026foundad} trains a lightweight nonlinear projector using synthetic defects to map anomalous features toward normal features. 

Despite remarkable progress in FS-IAD, most existing methods rely on a single view/detection paradigm, which makes them susceptible to view-specific bias. For instance, patch matching is sensitive to unseen normal variations in appearance~\cite{xie2023pushing,damm2025anomalydino}; Distribution modeling often finds it difficult to estimate normal feature distributions with scarce normal reference images, while unreliable distribution tends to produce inaccurate likelihood of anomalies~\cite{huang2022registration}; Text-guided scoring has difficulty distinguishing subtle local defects due to insufficient fine-grained visual-textual alignment~\cite{lv2025oneforall,tao2025kag}. In addition, methods based on category-specific training often require considerable re-training overhead when adapting to a new category~\cite{fang2023fastrecon}, while methods trained on synthetic anomalies may generalize poorly due to the distribution gap between synthetic and real defects~\cite{zhang2024realnet}. These limitations motivate us to combine multi-view information from distinct detection mechanisms. 

\subsection{Multi-View Anomaly Score Fusion}

Although most methods rely on a single view to perform FS-IAD, few recent methods also start to explore incorporating additional views. They basically combine information from more than one view using static fusion strategies (e.g., simple averaging or manually set weights). Specifically, WinCLIP+~\cite{jeong2023winclip} averages the visual and text-induced anomaly score maps, PromptAD~\cite{li2024promptad} combines them via harmonic averaging, and FADE~\cite{li2024fade} fuses them with manually-set weights. However, such static fusion strategies apply the same fixed rule across the entire score map and lack flexibility. As a comparison, our method dynamically fuses multi-view anomaly score maps under the guidance of cross-view agreement.

\subsection{Anomaly Score Smoothing}

Existing IAD methods typically apply fixed-filter smoothing (e.g., a Gaussian kernel) to anomaly score maps as a separate post-processing step~\cite{roth2022patchcore,damm2025anomalydino,lendering2026subspacead,seo2026anoco}. Because a fixed filter applies the same smoothing kernel across the entire score map, it treats isolated false alarms and genuine defects equally. Consequently, it struggles to balance false alarm suppression and detection boundary sharpness: weak smoothing fails to remove scattered false alarms, whereas strong smoothing blurs detection boundaries and weakens responses on small defects~\cite{bae2023pni}. In this paper, we jointly perform multi-view fusion and smoothing in an adaptive manner, striking a better balance between false alarm suppression and detection boundary sharpness.
\section{Multi-view Consensus Equilibrium (MVCE)}
\label{sec:method}

\begin{figure*}[t]
    \centering
    \includegraphics[width=\textwidth]{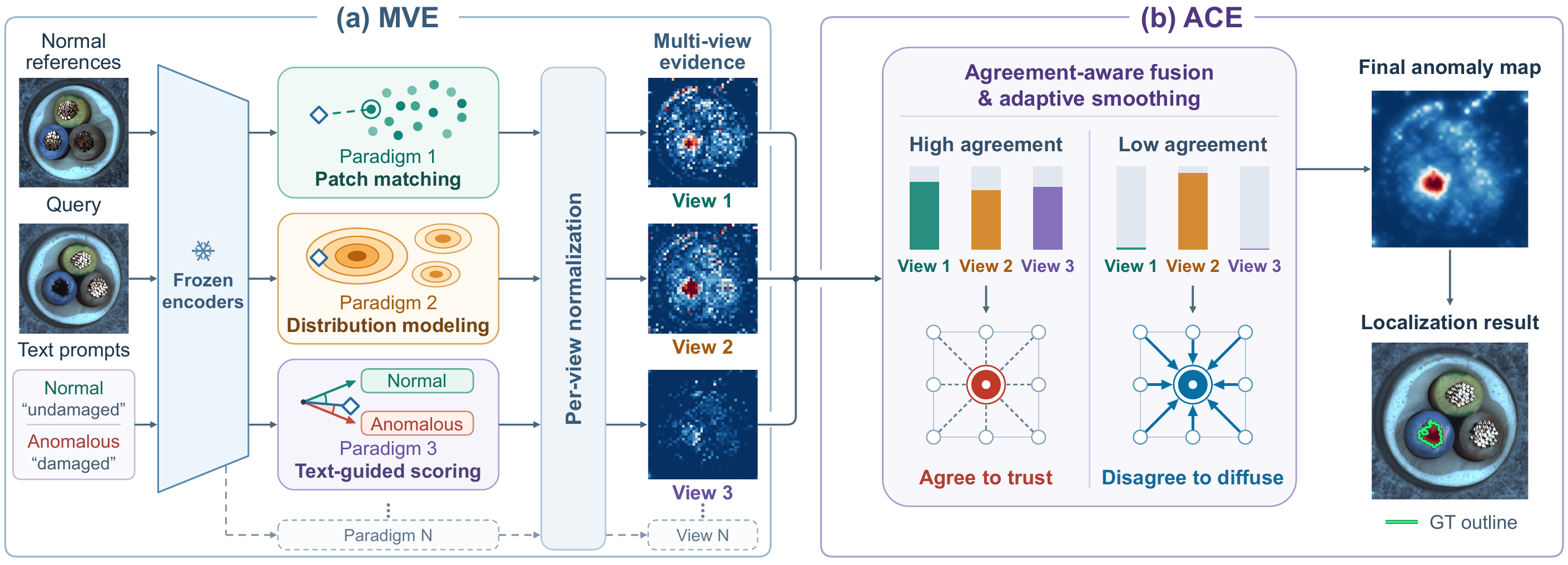}
    \caption{{The MVCE framework:} 
    {(a) MVE} extracts anomaly score maps from multiple FS-IAD paradigms and normalizes them to obtain comparable multi-view evidence. 
    {(b) ACE} unifies agreement-aware fusion and adaptive smoothing, adaptively balancing multi-view evidence and neighbor score diffusion by cross-view agreement to produce the final anomaly map (``agree to trust, disagree to diffuse'').}
    \label{fig:framework}
\end{figure*}

In this section, we first formally formulate the FS-IAD task (Sec.~\ref{sec:problem}). Then, we detail the proposed FS-IAD framework MVCE's two core modules, Multi-View Evidence Extraction (MVE) and Agreement-guided Consensus Equilibrium (ACE), in Sec.~\ref{sec:mve} and Sec.~\ref{sec:ace}, respectively. An overview of MVCE is shown in Fig.~\ref{fig:framework}.

\subsection{Task Formulation}
\label{sec:problem}

In FS-IAD, we are given only $K$ normal reference images $\mathcal{I}_{\mathrm{ref}} = \{I_k\}_{k=1}^{K}$ from each target category, with each image $I_k \in \mathbb{R}^{H \times W \times 3}$. No anomalous image is given considering its scarce nature. Given a query image $I_q \in \mathbb{R}^{H \times W \times 3}$, the goal is to predict an image-level anomaly score $s_{\mathrm{img}} \in \mathbb{R}$ for anomaly classification and a pixel-level anomaly map $\mathbf{M} \in \mathbb{R}^{H \times W}$ for anomaly localization, where higher scores indicate higher likelihood of anomaly.

\subsection{Multi-View Evidence Extraction}
\label{sec:mve}

As shown in Fig.~\ref{fig:framework}(a), MVE selects a set of FS-IAD paradigms $\mathcal{V}$ as multiple detection views, which produce multiple $h \times w$ anomaly score maps. MVE is designed to be modular, i.e., one can select different FS-IAD paradigms. Anomaly scores from all views are then independently normalized to a common scale as the comparable multi-view evidence. Next, we detail each step of MVE as follows: 

\textbf{(1) Extraction of multi-view anomaly score maps.} As the first step of MVE, we leverage three representative FS-IAD paradigms (patch matching, distribution modeling, and text-guided scoring), i.e., $\mathcal{V} = \{\mathrm{pm}, \mathrm{dm}, \mathrm{ts}\}$. All three views share a single frozen DINOv3 backbone~\cite{simeoni2025dinov3} to avoid repeated feature extraction. With a single forward pass, we extract the visual patch embedding $\mathbf{f}_i \in \mathbb{R}^{C}$ for each patch $i \in \{1, \dots, N\}$ ($N = hw$) by averaging patch tokens across selected DINOv3 blocks, and obtain the text-aligned patch embedding $\tilde{\mathbf{f}}_i \in \mathbb{R}^{C_t}$ via the dino.txt visual head~\cite{jose2025dinotxt}. Meanwhile, the normal and anomalous text prototypes $\mathbf{t}_{\mathrm{norm}}, \mathbf{t}_{\mathrm{anom}} \in \mathbb{R}^{C_t}$ are precomputed using the dino.txt text encoder. Following prior work~\cite{damm2025anomalydino,lendering2026subspacead}, we augment each reference image $I_k \in \mathcal{I}_{\mathrm{ref}}$ with $R-1$ rotated versions to account for orientation variations, forming an expanded set of $K\cdot R$ reference images. Each detection paradigm is elaborated below:

1) Patch matching ($v = \mathrm{pm}$) computes the minimum cosine distance from the $i$-th query patch embedding $\mathbf{f}_i$ to a normal patch feature bank $\mathcal{B} \subset \mathbb{R}^{C}$, which is constructed from the expanded set of reference images:
\begin{equation}
    r_i^{\mathrm{pm}} = \min_{\mathbf{b} \in \mathcal{B}} \left(1 - \frac{\mathbf{f}_i^{\top}\mathbf{b}}{\|\mathbf{f}_i\|_2 \|\mathbf{b}\|_2}\right).
    \label{eq:view_pm}
\end{equation}

2) Distribution modeling ($v = \mathrm{dm}$) first fits a full-dimensional PCA transform to the visual patch embeddings from the expanded reference set to decorrelate feature dimensions. Each embedding is projected as $\mathbf{z}_i = \mathbf{W}_{\mathrm{pca}}(\mathbf{f}_i - \boldsymbol{\mu}_{\mathrm{pca}}) \in \mathbb{R}^{C}$. To capture diverse normal patterns, we partition the projected reference embeddings into $G$ clusters via $k$-means and fit a diagonal Gaussian $\mathcal{N}(\boldsymbol{\mu}_g, \mathrm{diag}(\boldsymbol{\sigma}_g^2))$ to each cluster $g$. We compute the minimum negative log-likelihood of the projected query patch embedding $\mathbf{z}_i$ across the $G$ Gaussian components, with the constant term and multiplicative factor discarded, to obtain the anomaly score:
\begin{equation}
    r_i^{\mathrm{dm}} = \min_{1 \le g \le G} \sum_{c=1}^{C} \left[\frac{(z_{i,c} - \mu_{g,c})^2}{\sigma_{g,c}^{2}} + \log \sigma_{g,c}^{2}\right].
    \label{eq:view_dm}
\end{equation}

3) Text-guided scoring ($v = \mathrm{ts}$) computes the cosine similarities between the text-aligned query patch embedding $\tilde{\mathbf{f}}_i$ and the anomalous/normal text prototype $\mathbf{t}_{\mathrm{anom}}$/$\mathbf{t}_{\mathrm{norm}}$ (all $\ell_2$-normalized). The anomaly score is the difference between $\tilde{\mathbf{f}}_i$'s similarity to $\mathbf{t}_{\mathrm{anom}}$ and $\mathbf{t}_{\mathrm{norm}}$:
\begin{equation}
    r_i^{\mathrm{ts}} = \tilde{\mathbf{f}}_i^{\top}\mathbf{t}_{\mathrm{anom}} - \tilde{\mathbf{f}}_i^{\top}\mathbf{t}_{\mathrm{norm}}.
    \label{eq:view_ts}
\end{equation}

\textbf{(2) Normalization of multi-view anomaly score maps.}
Different detection views rely on distinct detection mechanisms and produce anomaly scores on different scales, making direct comparison across views difficult. To bring the anomaly scores onto a common scale without view-specific tuning, MVE first applies each detection paradigm to reference images to collect scores of reference patches. For each view $v \in \mathcal{V}$, we use the median reference patch score $m_v$ as the normal baseline, and define the normalization scale $\tau_v$ as the $q$-quantile of $\max(r - m_v,\, 0)$ over the reference patch scores $r$. Each raw query patch score $r_i^{v}$ is then converted into a non-negative standardized residual $\hat{r}_i^{v}$ and passed through a smooth nonlinear mapping to obtain the normalized evidence $e_i^{v}$:
\begin{equation}
    \hat{r}_i^{v} = \max\!\left(0,\, \frac{r_i^{v} - m_v}{\tau_v}\right), \quad
    e_i^{v} = \hat{r}_i^{v}\!\left(1 - \frac{1}{\sqrt{1 + (\hat{r}_i^{v})^2}}\right).
    \label{eq:normalization}
\end{equation}

According to Taylor expansion, when $\hat{r}_i^{v}$ is very small ($\hat{r}_i^{v} \to 0^{+}$), $e_i^{v} \approx \frac{1}{2}(\hat{r}_i^{v})^3$, which can strongly suppress small fluctuations near the normal baseline. In contrast, when $\hat{r}_i^{v}$ is large ($\hat{r}_i^{v} \gg 1$), $e_i^{v} \approx \hat{r}_i^{v} - 1$, which grows linearly and preserves strong anomaly responses. Because this normalization depends only on each view's own reference score distribution, MVE can accommodate different detection paradigms in a modular manner. In our implementation, the resultant comparable multi-view evidence $\{e_i^{v}\}_{v \in \mathcal{V}}$ is then passed to ACE.

\subsection{Agreement-Guided Consensus Equilibrium}
\label{sec:ace}

As shown in Fig.~\ref{fig:framework}(b), ACE takes the multi-view evidence from MVE as input and produces the final anomaly map based on the ``agree to trust, disagree to diffuse'' principle. Specifically, ACE first performs agreement-aware fusion without manual view weighting and modulates the fused evidence with DINOv3 attention. Then, ACE uses cross-view agreement to guide adaptive smoothing through a strictly convex patch-graph objective, whose unique consensus equilibrium can be efficiently approximated via Jacobi iterations. We detail each step of ACE below:

\textbf{(1) Agreement-aware fusion.} Given the multi-view evidence $\{e_i^{v}\}_{v \in \mathcal{V}}$ of the $i$-th patch, the first step of ACE is to perform agreement-aware fusion. To this end, we not only fuse the evidence of each view $e_i^{v}$, but also fuse the minimum evidence value for each pair of views $\min(e_i^{u}, e_i^{v})$. This is because the minimum evidence of each view pair can be regarded as a reflection of agreement, since it is high only when both views provide strong evidence. As we use three views ($|\mathcal{V}| = 3$), the preliminary fused evidence $e_i^{\mathrm{fus}}$ is computed by averaging the three individual-view evidence values together with the three view pair minima:
\begin{equation}
    e_i^{\mathrm{fus}}
    = \frac{1}{6}\!\left(\sum_{v \in \mathcal{V}} e_i^{v}
       + \sum_{\{u, v\} \subset \mathcal{V},\, u \neq v} \min(e_i^{u}, e_i^{v})\right).
\label{eq:consensus}
\end{equation}

To facilitate interpretation, Eq.~\eqref{eq:consensus} can be equivalently transformed into the following form:
\begin{equation}
    e_i^{\mathrm{fus}}
    = \bar{e}_i - \frac{\max_{v \in \mathcal{V}} e_i^{v} - \min_{v \in \mathcal{V}} e_i^{v}}{6},
    \label{eq:consensus1}
\end{equation}
where $\bar{e}_i = \frac{1}{3}\sum_{v \in \mathcal{V}} e_i^{v}$ is the mean evidence of all views, and $\max_{v \in \mathcal{V}} e_i^{v} - \min_{v \in \mathcal{V}} e_i^{v}$ represents the range of the evidence across views (i.e., the difference between the highest and lowest view scores), which directly reflects cross-view disagreement in the preliminary fusion. 

Afterwards, we modulate the preliminary fused evidence with DINOv3's CLS-to-patch attention scores, which tend to highlight salient foreground regions. Note that the attention scores can be simultaneously obtained during feature extraction without any extra forward pass of the backbone. Specifically, we extract the pre-softmax CLS-to-patch attention logits from heads of several blocks in the DINOv3 backbone. Then, we apply min-max normalization to each head's logits, and average the normalized logits across heads and blocks to  
obtain patch-level attention scores $\{a_i\}_{i=1}^{N}$ with $a_i \in [0, 1]$. We then define the attention modulation factor $\omega_i = 1 + \max(0,\, a_i - \frac{1}{N}\sum_{j=1}^{N} a_j)$ and compute the modulated fused evidence $\tilde{e}_i = \omega_i e_i^{\mathrm{fus}}$. In this way, the modulation boosts the evidence of patches whose attention score is higher than the mean, while keeping it unchanged otherwise. Besides, the modulation is bounded as $\omega_i \in [1, 2)$, and $e_i^{\mathrm{fus}}=0$ still yields $\tilde{e}_i=0$.

\textbf{(2) Adaptive smoothing and consensus equilibrium.}
To enable adaptive smoothing, ACE first defines a view disagreement score $\delta_i \in [0, 1]$ at each patch from the multi-view evidence $\{e_i^{v}\}_{v \in \mathcal{V}}$:
\begin{equation}
    \delta_i =
    \begin{cases}
        \dfrac{\max_{v \in \mathcal{V}} e_i^{v} - \min_{v \in \mathcal{V}} e_i^{v}}{\sum_{v \in \mathcal{V}} e_i^{v}}, & \text{if } \sum_{v \in \mathcal{V}} e_i^{v} > 0, \\[6pt]
        0, & \text{otherwise.}
    \end{cases}
    \label{eq:disagreement}
\end{equation}
Since $e_i^{v} \ge 0$, $\delta_i$ is scale-invariant and bounded in $[0, 1]$. We use several representative cases to illustrate how $\delta_i$ reflects cross-view disagreement: For any $e > 0$, the multi-view evidence with full agreement across all three views, i.e., $(e, e, e)$ or $(0, 0, 0)$, gives the lowest disagreement $\delta_i = 0$. By contrast, the multi-view evidence $(e, 0, 0)$ gives the highest disagreement $\delta_i = 1$, while $(e, e, 0)$ gives $\delta_i = 1/2$. Combining Eqs.~\eqref{eq:consensus1} and~\eqref{eq:disagreement}, we can also see that $e_i^{\mathrm{fus}} = \bar{e}_i(1 - \delta_i/2)$, which indicates that higher cross-view disagreement will reduce the fused evidence to a larger extent (capped at $50\%$). 

Then, we view each patch as a node, and build an $8$-connected graph over the patch grid. The edges of the graph are collected as an edge set $\mathcal{E}$. For the $i$-th patch, its neighbors are collected as a neighbor set $\mathcal{N}(i)$, and its degree $d_i = |\mathcal{N}(i)|$. Thus, border patches yield $d_i<8$, otherwise $d_i=8$. The graph's adjacency matrix is denoted by $\mathbf{A} \in \{0, 1\}^{N \times N}$, while $\mathbf{D} = \mathrm{diag}(d_1, \dots, d_N)$ and $\mathbf{L} = \mathbf{D} - \mathbf{A}$ denote its degree matrix and graph Laplacian. Next, we define a diagonal trust-weight matrix $\boldsymbol{\Lambda} = \mathrm{diag}(\lambda_1, \dots, \lambda_N)$ with $\lambda_i = d_i / (1 + \delta_i)$. Let $\mathbf{u} \in \mathbb{R}^{N}$ denote the smoothed patch-level anomaly score vector, which is obtained by minimizing the following quadratic objective:
\begin{equation}
\begin{aligned}
    \mathcal{J}(\mathbf{u})
    &= \frac{1}{2}(\mathbf{u} - \tilde{\mathbf{e}})^{\top}\boldsymbol{\Lambda}(\mathbf{u} - \tilde{\mathbf{e}}) + \frac{1}{2}\mathbf{u}^{\top}\mathbf{L}\mathbf{u} \\
    &= \frac{1}{2}\sum_{i=1}^{N} \lambda_i (u_i - \tilde{e}_i)^2 + \frac{1}{2}\sum_{\{i, j\} \in \mathcal{E}} (u_i - u_j)^2,
\end{aligned}
\label{eq:ace_obj}
\end{equation}
where $\tilde{\mathbf{e}} = [\tilde{e}_1, \dots, \tilde{e}_N]^{\top}$ is the vector of modulated fused evidence from the previous agreement-aware fusion. As shown by Eq.~\eqref{eq:ace_obj}, $u_i$ is encouraged to be close to its corresponding modulated fused evidence $\tilde{e}_i$ when the disagreement score $\delta_i$ is small (yielding a higher relative trust weight $\lambda_i$), which reflects the principle ``agree to trust''. Otherwise, $u_i$ is allowed to deviate from $\tilde{e}_i$, and $u_i$ is supposed to be close to the score $u_j$ of the $j$-th patch if the edge $\{i, j\}$ exists (i.e., being neighbor patches). Thus, the $i$-th patch's score is determined by ``diffusing'' neighbor patches' scores to itself, which reflects the principle ``disagree to diffuse''.  Besides, when we design the trust weight $\lambda_i = d_i / (1 + \delta_i)$, multiplying by $d_i$ is used to balance the two terms in Eq.~\eqref{eq:ace_obj}, because the second term is relevant to the degree $d_i$. When $\mathcal{J}(\mathbf{u})$ is minimized, we can reach the state of \textbf{\textit{consensus equilibrium}} \cite{bindel2015how}. Since $\boldsymbol{\Lambda}$ is positive definite and $\mathbf{L}$ is positive semidefinite, $\mathcal{J}(\mathbf{u})$ is strictly convex and has a unique minimizer $\mathbf{u}^{*}$. Therefore, we can solve this optimization problem by setting the objective $\mathcal{J}(\mathbf{u})$'s derivative, $\nabla \mathcal{J}(\mathbf{u}) = \mathbf{0}$, which yields $(\boldsymbol{\Lambda} + \mathbf{L})\mathbf{u}^{*} = \boldsymbol{\Lambda}\tilde{\mathbf{e}}$. Thus, when reaching the consensus equilibrium at each patch, we can substitute $\lambda_i = d_i / (1 + \delta_i)$ and obtain:
\begin{equation}
    u_i^{*} =
    \frac{1}{2 + \delta_i}
    \tilde{e}_i +
    \frac{1 + \delta_i}{2 + \delta_i}
    \left(\frac{1}{d_i}\sum_{j \in \mathcal{N}(i)} u_j^{*}\right).
    \label{eq:ace_local}
\end{equation}
Details are provided in the Appendix. As shown by Eq.~\eqref{eq:ace_local}, $ u_i^{*}$ is determined by both the modulated fused evidence $\tilde{e}_i$ and the neighbor patches' scores $u^*_j$. When the disagreement score $\delta_i$ rises, $u_i^{*}$ relies less on $\tilde{e}_i$ and more on neighbor patches' scores $u^*_j$, which is consistent with our ``agree to trust, disagree to diffuse'' principle.

\textbf{(3) Jacobi solver for efficiency.}
To solve the optimization problem in a highly efficient manner, we avoid explicitly inverting $\boldsymbol{\Lambda} + \mathbf{L}$. Instead, we approximate the consensus equilibrium $\mathbf{u}^{*}$ via Jacobi iteration, which admits a uniform convergence guarantee:
\begin{proposition}[Uniqueness and Uniform Contraction]
\label{prop:ace}
On any $8$-connected patch grid ($h, w \ge 2$) with $\delta_i \in [0, 1]$ and $\lambda_i = d_i / (1 + \delta_i)$, $\mathcal{J}(\mathbf{u})$ in Eq.~\eqref{eq:ace_obj} is strictly convex and admits a unique minimizer $\mathbf{u}^{*}$. Moreover, the Jacobi iteration
\begin{equation}
    u_i^{(t+1)} = \frac{1}{2 + \delta_i}\tilde{e}_i + \frac{1 + \delta_i}{2 + \delta_i}\frac{1}{d_i}\sum_{j \in \mathcal{N}(i)} u_j^{(t)}
    \label{eq:jacobi}
\end{equation}
converges globally to $\mathbf{u}^{*}$ from any $\mathbf{u}^{(0)} \in \mathbb{R}^{N}$ with the grid-size-independent bound
\begin{equation}
    \|\mathbf{u}^{(t)} - \mathbf{u}^{*}\|_{\infty} \le \left(\frac{2}{3}\right)^{t} \|\mathbf{u}^{(0)} - \mathbf{u}^{*}\|_{\infty}.
    \label{eq:contraction}
\end{equation}
\end{proposition}
\noindent The proof is provided in the Appendix. Initialized with $\mathbf{u}^{(0)} = \tilde{\mathbf{e}}$, Jacobi updates can be efficiently implemented on the GPU. We iterate until the normalized equilibrium residual meets the following stopping criterion:
\begin{equation}
    \frac{\|(\boldsymbol{\Lambda} + \mathbf{L})\mathbf{u}^{(t)} - \boldsymbol{\Lambda}\tilde{\mathbf{e}}\|_{\infty}}{\max\!\left(1,\, \|\boldsymbol{\Lambda}\tilde{\mathbf{e}}\|_{\infty}\right)} < \varepsilon.
    \label{eq:ace_stopping}
\end{equation}
The Jacobi iteration is subject to a maximum of $T_{\max}$ iterations, with the solver settings specified in the Appendix. 

\textbf{(4) Anomaly scoring.}
Without applying any additional fixed-filter smoothing, we reshape the converged solution $\hat{\mathbf{u}}$ into an $h \times w$ patch-level anomaly score map and bilinearly upsample it to the original image size ($H \times W$) to obtain the pixel-level anomaly map $\mathbf{M}$. For image-level scoring, we bi-linearly resize the same $h \times w$ map to a fixed resolution $H_s \times W_s$ (specified in Sec.~\ref{sec:exp}) for consistent spatial pooling, and compute $s_{\mathrm{img}}$ as the mean of the top-$1\%$ highest-scoring pixels to emphasize high anomaly responses while reducing sensitivity to individual outliers.

\section{Experiments}
\label{sec:exp}

\subsection{Experimental Setup}
\label{sec:setup}

Following previous FS-IAD works, we evaluate the proposed MVCE on three commonly-used IAD benchmarks: MVTec AD~\cite{bergmann2019mvtec}, VisA~\cite{zou2022spot}, and MPDD~\cite{jezek2021deep}. $K \in \{1, 2, 4\}$ normal reference images are used on each category of a benchmark. All locally conducted experiments are repeated on five random seeds to report the average performance. Following the standard protocol~\cite{bergmann2019mvtec,jeong2023winclip,lendering2026subspacead}, we report image-level Area Under Receiver Operating Characteristic Curve (I-AUROC) and image-level Area Under Precision-Recall Curve (I-AUPR) to evaluate the anomaly classification performance, and pixel-level AUROC (P-AUROC) and Area Under the Per-Region-Overlap (AU-PRO) to evaluate the anomaly localization performance. We compare the proposed MVCE against eight state-of-the-art training-free and training-based FS-IAD methods.

\subsection{Implementation Details}
\label{sec:impl}

All of our experiments are conducted on a single NVIDIA RTX PRO 6000 GPU. We use a shared frozen DINOv3 ViT-L/16 backbone with frozen dino.txt projection heads~\cite{simeoni2025dinov3,jose2025dinotxt}. Following the prior work \cite{lendering2026subspacead}, $H_s\times W_s$ is set to $672 \times 672$, which also serves as the input resolution of backbone. The reference expansion factor $R=30$. We extract visual features and attention logits from Transformer blocks $\{16,18,20\}$. For the view of patch matching, we set the patch bank capacity $M_{\mathrm{ref}}=4096K$. For the view of distribution modeling, we set the number of Gaussian clusters $G=8$. For normalization of multi-view anomaly score maps, we set the normalization percentile $q=0.99$. More details are provided in the Appendix.

\begin{table*}[t]
\centering
\caption{Few-shot anomaly detection and localization on MVTec AD, VisA, and MPDD (in \%).
TF denotes training-free methods (\checkmark).
SubspaceAD (DINOv3-L) uses the same visual backbone as MVCE.
The best and second-best results at the displayed precision are \textbf{bolded} and \underline{underlined}, respectively.
Baseline sources and evaluation details are provided in Appendix.}
\label{tab:mvce_fewshot}
\scriptsize
\setlength{\tabcolsep}{3pt}
\renewcommand{\arraystretch}{0.95}
\resizebox{\textwidth}{!}{%
\begin{tabular}{@{}clccccccccccccc@{}}
\toprule
& & & \multicolumn{4}{c}{MVTec AD} & \multicolumn{4}{c}{VisA} & \multicolumn{4}{c}{MPDD} \\
\cmidrule(lr){4-7}\cmidrule(lr){8-11}\cmidrule(lr){12-15}
$K$ & Method & TF & I-AUROC & I-AUPR & P-AUROC & AU-PRO & I-AUROC & I-AUPR & P-AUROC & AU-PRO & I-AUROC & I-AUPR & P-AUROC & AU-PRO \\
\midrule
$1$ & SPADE~\cite{cohen2020sub} & \checkmark & 81.0 & 90.6 & 91.2 & 83.9 & 79.5 & 82.0 & 95.6 & 84.1 & 56.3 & 65.1 & 95.5 & 83.8 \\
 & PatchCore~\cite{roth2022patchcore} & \checkmark & 83.4 & 92.2 & 92.0 & 79.7 & 79.9 & 82.8 & 95.4 & 80.5 & 57.6 & 63.5 & 94.0 & 79.8 \\
 & WinCLIP+~\cite{jeong2023winclip} & \checkmark & 93.1 & 96.5 & 95.2 & 87.1 & 83.8 & 85.1 & 96.4 & 85.1 & 67.3 & 72.3 & 92.6 & 82.8 \\
 & PromptAD~\cite{li2024promptad} & & 94.6 & 97.1 & 95.9 & 87.9 & 86.9 & 88.4 & 96.7 & 85.1 & 66.0 & 70.8 & 94.1 & 81.4 \\
 & AnomalyDINO~\cite{damm2025anomalydino} & \checkmark & 96.6 & 98.2 & 96.8 & 92.7 & 87.4 & 89.0 & 97.8 & 92.5 & 74.7 & 76.0 & 95.6 & 88.2 \\
 & INP-Former~\cite{luo2025inpformer} & & 95.4 & 97.7 & 96.8 & 92.6 & 92.1 & 92.7 & 97.7 & 92.2 & 74.4 & \underline{77.5} & 97.7 & 92.7 \\
 & FoundAD~\cite{zhai2026foundad} & & 94.9 & 97.4 & 96.8 & 93.1 & 92.0 & 91.6 & \underline{98.2} & 93.6 & \underline{75.2} & 76.7 & 97.2 & 91.7 \\
 & SubspaceAD (DINOv2-G)~\cite{lendering2026subspacead} & \checkmark & \underline{97.1} & \underline{98.6} & \underline{97.5} & 93.7 & \underline{93.4} & \underline{93.1} & \underline{98.2} & 93.5 & 71.7 & 73.2 & \underline{97.8} & \underline{94.2} \\
 & SubspaceAD (DINOv3-L)~\cite{lendering2026subspacead} & \checkmark & 96.2 & 98.1 & 97.3 & \underline{94.4} & 92.0 & 92.1 & 98.0 & \underline{94.0} & 75.0 & 76.7 & 97.2 & 92.8 \\
 & MVCE (Ours) & \checkmark & \textbf{97.8} & \textbf{99.1} & \textbf{97.8} & \textbf{95.9} & \textbf{94.3} & \textbf{93.8} & \textbf{98.6} & \textbf{96.0} & \textbf{81.0} & \textbf{83.5} & \textbf{98.2} & \textbf{95.0} \\
\midrule
$2$ & SPADE & \checkmark & 82.9 & 91.7 & 92.0 & 85.7 & 80.7 & 82.3 & 96.2 & 85.7 & 58.9 & 66.3 & 96.1 & 86.3 \\
 & PatchCore & \checkmark & 86.3 & 93.8 & 93.3 & 82.3 & 81.6 & 84.8 & 96.1 & 82.6 & 62.9 & 68.3 & 94.9 & 83.1 \\
 & WinCLIP+ & \checkmark & 94.4 & 97.0 & 96.0 & 88.4 & 84.6 & 85.8 & 96.8 & 86.2 & 68.9 & 73.7 & 92.7 & 83.6 \\
 & PromptAD & & 95.7 & 97.9 & 96.2 & 88.5 & 88.3 & 90.0 & 97.1 & 85.8 & 66.7 & 70.7 & 93.9 & 81.1 \\
 & AnomalyDINO & \checkmark & 96.9 & 98.2 & 97.0 & 93.1 & 89.7 & 90.7 & 98.0 & 93.4 & 76.7 & 78.6 & 96.2 & 89.4 \\
 & INP-Former & & 96.5 & 98.5 & 97.2 & 93.2 & \underline{95.0} & \textbf{94.9} & 98.0 & 93.3 & 78.2 & \underline{81.1} & 97.9 & 93.4 \\
 & FoundAD & & 95.2 & 97.7 & 96.9 & 93.3 & 92.8 & 92.3 & \underline{98.4} & 93.9 & 78.1 & 79.3 & 97.5 & 92.7 \\
 & SubspaceAD (DINOv2-G) & \checkmark & \underline{97.6} & \underline{98.8} & \underline{97.7} & 94.1 & 93.7 & 93.3 & 98.3 & 93.6 & 76.4 & 76.4 & \underline{98.1} & \underline{95.0} \\
 & SubspaceAD (DINOv3-L) & \checkmark & 97.0 & 98.5 & 97.5 & \underline{94.7} & 93.8 & 93.5 & 98.1 & \underline{94.5} & \underline{78.4} & 79.3 & 97.4 & 93.5 \\
 & MVCE (Ours) & \checkmark & \textbf{98.2} & \textbf{99.3} & \textbf{98.0} & \textbf{96.2} & \textbf{95.3} & \underline{94.5} & \textbf{98.7} & \textbf{96.3} & \textbf{83.7} & \textbf{86.1} & \textbf{98.4} & \textbf{95.6} \\
\midrule
$4$ & SPADE & \checkmark & 84.8 & 92.5 & 92.7 & 87.0 & 81.7 & 83.4 & 96.6 & 87.3 & 59.4 & 66.9 & 96.8 & 88.3 \\
 & PatchCore & \checkmark & 88.8 & 94.5 & 94.3 & 84.3 & 85.3 & 87.5 & 96.8 & 84.9 & 68.3 & 72.3 & 95.9 & 85.7 \\
 & WinCLIP+ & \checkmark & 95.2 & 97.3 & 96.2 & 89.0 & 87.3 & 88.8 & 97.2 & 87.6 & 69.9 & 74.7 & 92.7 & 84.1 \\
 & PromptAD & & 96.6 & 98.5 & 96.5 & 90.5 & 89.1 & 90.8 & 97.4 & 86.2 & 66.7 & 70.7 & 94.8 & 83.2 \\
 & AnomalyDINO & \checkmark & 97.7 & 98.7 & 97.2 & 93.4 & 92.6 & 92.9 & 98.2 & 94.1 & 78.0 & 80.0 & 96.8 & 90.7 \\
 & INP-Former & & 98.0 & \underline{99.1} & 97.5 & 93.7 & \textbf{96.0} & \textbf{95.6} & 98.2 & 94.0 & 81.4 & \underline{84.6} & \underline{98.4} & 94.7 \\
 & FoundAD & & 95.6 & 97.9 & 97.0 & 93.5 & 92.8 & 92.3 & \underline{98.4} & 94.1 & \underline{81.8} & 83.6 & 97.8 & 93.5 \\
 & SubspaceAD (DINOv2-G) & \checkmark & 97.9 & 99.0 & \underline{97.8} & 94.3 & 94.7 & 94.3 & \underline{98.4} & 93.8 & 80.3 & 79.8 & 98.3 & \underline{95.6} \\
 & SubspaceAD (DINOv3-L) & \checkmark & \underline{98.2} & 99.0 & 97.6 & \underline{95.0} & \underline{94.8} & 94.2 & 98.2 & \underline{94.7} & 81.4 & 82.3 & 97.5 & 93.9 \\
 & MVCE (Ours) & \checkmark & \textbf{99.0} & \textbf{99.6} & \textbf{98.1} & \textbf{96.5} & \textbf{96.0} & \underline{95.1} & \textbf{98.7} & \textbf{96.5} & \textbf{87.0} & \textbf{89.3} & \textbf{98.7} & \textbf{96.3} \\
\bottomrule
\end{tabular}%
}
\end{table*}

\subsection{Comparison with State-of-the-Art Methods}
\label{sec:main_results}

In Table~\ref{tab:mvce_fewshot}, we compare MVCE's performance with state-of-the-art FS-IAD methods on mainstream IAD benchmarks. As shown by the table, without training based on backpropagation, MVCE achieves the best overall performance across different benchmarks and shot counts $K$. More concretely, MVCE constantly outperforms all compared training-free methods on all metrics and benchmarks. When compared with training-based methods, it has also been the best performer in all cases expect for the 2/4-shot I-AUPR on VisA, where MVCE is the second best performer that is only slightly worse than INP-Former. For image-level detection, MVCE delivers its largest gains on MPDD benchmark, improving I-AUROC by $5.2$--$5.8\%$ and I-AUPR by $4.7$--$6.0\%$ over the strongest competing method. For pixel-level detection, MVCE brings about notable gain to the AU-PRO, outperforming the strongest competing methods by $1.5\%$ on MVTec AD, $1.8$--$2.0\%$ on VisA, and $0.6$--$0.8\%$ on MPDD.
In particular, MVCE possesses an evident advantage in low-shot anomaly localization. For example, MVCE achieves $95.9\%$/$96.0\%$ 1-shot AU-PRO on MVTec AD/VisA, which have already surpassed 4-shot AUPRO of the second best performer ($95.0\%$/$94.7\%$). Meanwhile, MVCE's 2-shot localization performance consistently exceeds or matches the 4-shot localization performance of compared methods in terms of all metrics. 


To isolate our framework's contribution from the backbone choice, we additionally test different backbone architectures for the overall second best competing method, SubspaceAD. We denote SubspaceAD that follows the setting in original paper \cite{lendering2026subspacead} by the suffix DINOv2-G, which is claimed by \cite{lendering2026subspacead} to be the best setting. Meanwhile, we use DINOv3-L suffix to denote SubspaceAD that shares the same DINOv3 ViT-L/16 visual backbone, input resolution and feature layers with MVCE. As shown in Table~\ref{tab:mvce_fewshot},  MVCE outperforms SubspaceAD (DINOv3-L) on every metric across all settings, while also surpassing SubspaceAD (DINOv2-G) throughout. Therefore, such results justify MVCE as an effective FS-IAD framework.


\subsection{Ablation Studies and Analysis}
\label{sec:ablation}

\begin{figure*}[t]
    \centering
    \includegraphics[width=\textwidth]{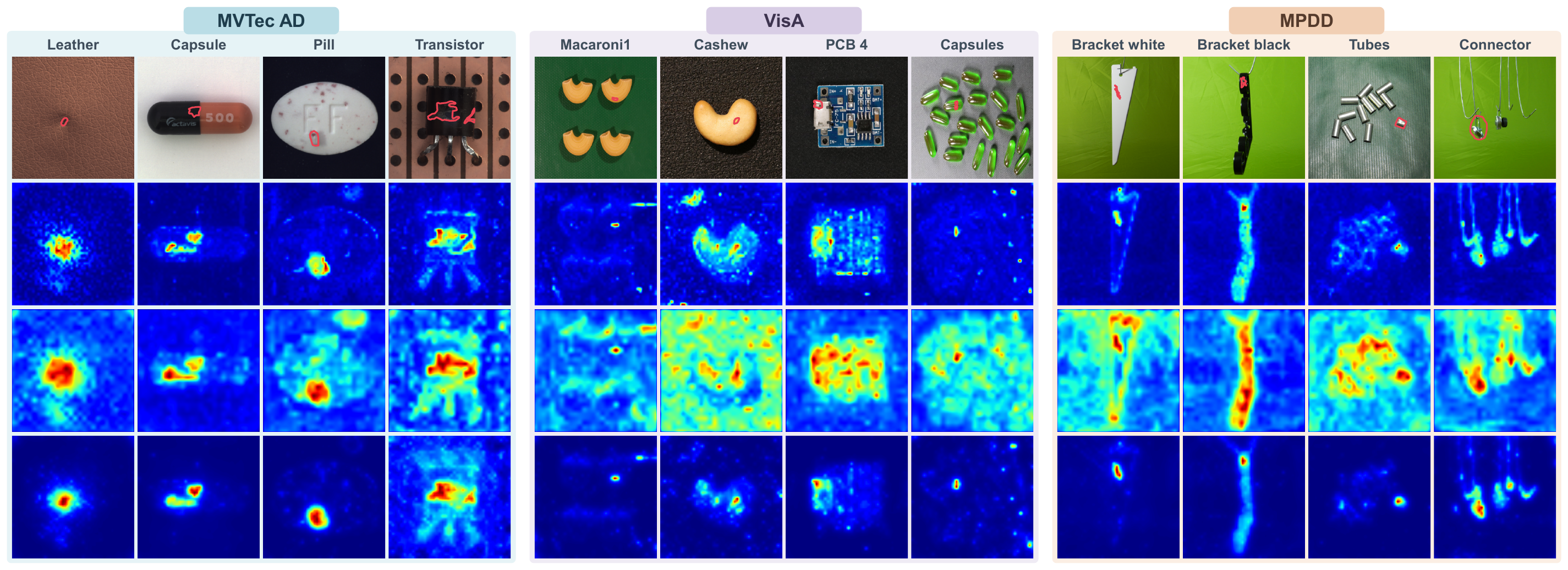}
    \caption{One-shot qualitative comparison across MVTec AD, VisA, and MPDD. Top to bottom: input image, SubspaceAD (DINOv2-G)~\cite{lendering2026subspacead}, INP-Former~\cite{luo2025inpformer}, and MVCE (Ours).}
    \label{fig:qualitative}
\end{figure*}

\begin{table}[t]
\centering
\caption{Ablation studies of MVCE. We report 1-shot results averaged on MVTec AD, VisA, and MPDD for ablation (in \%). P/D/T denote patch matching, distribution modeling, and text-guided scoring, respectively. Agr./Ada./Att. denote agreement-aware fusion, adaptive smoothing, and attention modulation, respectively.}
\label{tab:mvce_ablation}
\scriptsize
\setlength{\tabcolsep}{3pt}
\renewcommand{\arraystretch}{1.12}
\begin{tabular*}{\columnwidth}{@{\extracolsep{\fill}}ccc cccc@{}}
\toprule
\multicolumn{3}{c}{\multirow{2}{*}{Components}} 
& \multicolumn{2}{c}{Classification} 
& \multicolumn{2}{c}{Localization} \\
\cmidrule(lr){4-5}\cmidrule(lr){6-7}
& & & I-AUROC & I-AUPR & P-AUROC & AU-PRO \\
\midrule
\multicolumn{7}{l}{\textit{(a) MVE ablation}} \\
P & D & T & & & & \\
\cmidrule(r){1-3}
\checkmark & & & 89.1 & 90.5 & 98.0 & 94.8 \\
& \checkmark & & 87.8 & 89.0 & 98.0 & 94.8 \\
& & \checkmark & 83.1 & 87.2 & 85.2 & 77.2 \\
\checkmark & \checkmark & & 89.4 & 90.5 & \textbf{98.2} & 95.5 \\
\checkmark & & \checkmark & \textbf{91.0} & \textbf{92.6} & 97.7 & 94.6 \\
& \checkmark & \checkmark & 90.0 & 91.5 & 97.8 & 94.5 \\
\cmidrule{1-7}
\checkmark & \checkmark & \checkmark & \textbf{91.0} & 92.1 & \textbf{98.2} & \textbf{95.6} \\
\midrule
\multicolumn{7}{l}{\textit{(b) ACE ablation}} \\
Agr. & Ada. & Att. & & & & \\
\cmidrule(r){1-3}
& & \checkmark & 90.2 & 91.1 & 98.1 & 95.5 \\
\checkmark & & \checkmark & 90.9 & 91.9 & 98.1 & 95.5 \\
& \checkmark & \checkmark & 90.3 & 91.3 & 98.2 & \textbf{95.6} \\
\checkmark & \checkmark & & 90.7 & 91.6 & \textbf{98.3} & \textbf{95.6} \\
\cmidrule{1-7}
\checkmark & \checkmark & \checkmark & \textbf{91.0} & \textbf{92.1} & 98.2 & \textbf{95.6} \\
\bottomrule
\end{tabular*}
\end{table}

\textbf{Necessity of MVE.}
In Table~\ref{tab:mvce_ablation}(a), we demonstrate the necessity to combine multiple views. As shown by the table, using all three views  outperforms all one-view cases by at least $1.9\%$ in I-AUROC and $0.8\%$ in AU-PRO. When we remove one view, removing patch matching degrades both anomaly detection ($-1.0\%$ I-AUROC) and localization ($-1.1\%$ AU-PRO), while removing text-guided scoring causes a notable drop of $1.6\%$ in both I-AUROC and I-AUPR. Although combining patch matching with text-guided scoring already achieves satisfactory classification performance, using all three views further improves AU-PRO/P-AUROC by $1.0\%$/$0.5\%$. Thus, multi-view information is essential for achieving overall good performance. 


\textbf{Effectiveness of ACE.}
Table~\ref{tab:mvce_ablation}(b) isolates the contributions of agreement-aware fusion, adaptive smoothing, and attention modulation in ACE. Removing agreement-aware fusion and removing adaptive smoothing  jointly degrades I-AUROC by $0.8\%$ and I-AUPR by $1.0\%$. Meanwhile, removing either of them also brings performance loss to anomaly classification. Next, removing attention modulation alone degrades the classification performance as well, with the localization performance virtually unchanged. This demonstrates the effectiveness of ACE.


\textbf{Inference efficiency.}
MVCE costs $59.7$~ms per query image ($16.8$~FPS) and $1.5$~GiB peak GPU memory, achieving a $2.5\times$ speedup over SubspaceAD with the same DINOv3-L backbone ($149.2$~ms, $1.7$~GiB) and a $7.9\times$ speedup over SubspaceAD with DINOv2-G ($470.1$~ms, $24.4$~GiB). Owing to the computational efficiency of Jacobi iterations, ACE requires only $1.3$~ms per image, accounting for approximately $2.2\%$ of the overall inference latency. More results on ablation studies (e.g., normalization strategy) and sensitivity analysis (e.g., image resolution) are provided in the Appendix.

\subsection{Qualitative Results}
\label{sec:qualitative}

Figure~\ref{fig:qualitative} visualizes the $1$-shot anomaly score maps of MVCE, SubspaceAD (DINOv2-G) and INP-Former across MVTec AD, VisA, and MPDD. While both competing methods can localize defects to some extent, SubspaceAD (DINOv2-G) produces more false alarms on normal structures and textures, whereas INP-Former suffers from more diffused anomaly responses that obviously extend beyond defect boundaries. By contrast, MVCE is able to effectively suppress false alarms while yielding more accurate and sharper anomaly responses, even on subtle defects. Those results validate MVCE's ability to balance false alarm suppression and detection boundary sharpness.

\section{Conclusion and Limitations}
\label{sec:conclusion}

In this paper, we presented MVCE, a training-free FS-IAD framework motivated by the observation that anomaly score maps from distinct detection paradigms tend to agree on genuine defects yet diverge on false alarms. MVCE exploits the complementary strengths of multiple detection views through MVE and realizes the ``agree to trust, disagree to diffuse'' principle through ACE, which couples agreement-aware fusion with adaptive smoothing by formulating a strictly convex patch-graph objective. The resultant unique consensus equilibrium adaptively balances trust in multi-view evidence and diffusion of neighbors' scores, while it can be efficiently approximated via Jacobi iterations. Extensive experiments across $1$-, $2$-, and $4$-shot settings on MVTec AD, VisA, and MPDD demonstrate that MVCE achieves state-of-the-art detection performance. 

In our future work, we will focus on addressing two limitations of MVCE: First, MVCE currently focuses on appearance anomalies, while it has not been extended to other types of anomalies like logical anomalies. Second, MVCE lacks the ability to provide fine-grained categorization/interpretation on each view's detected anomalies, which can contribute to more in-depth explanation on MVCE's effectiveness.



\section*{LLM Usage Statement}
Large language models (LLMs) were used to assist with code development and language polishing of the manuscript. All LLM-assisted code and text were reviewed and verified by the authors. The authors take full responsibility for the scientific contributions and the contents of this paper.
{
    \small
    \bibliographystyle{ieeenat_fullname}
    \bibliography{main}

@String(CVPR= {IEEE Conf. Comput. Vis. Pattern Recog.})

@String(ICCV= {Int. Conf. Comput. Vis.})

@String(ECCV= {Eur. Conf. Comput. Vis.})

@String(ICPR = {Int. Conf. Pattern Recog.})

@String(BMVC= {Brit. Mach. Vis. Conf.})

@String(ICLR = {Int. Conf. Learn. Represent.})

@String(AAAI = {AAAI})

@String(CVPR  = {CVPR})

@String(ICCV  = {ICCV})

@String(ECCV  = {ECCV})

@String(ICPR  = {ICPR})

@String(BMVC  =	{BMVC})

@String(ICLR  = {ICLR})

@inproceedings{bergmann2019mvtec,
  author        = {Bergmann, Paul and Fauser, Michael and Sattlegger, David and Steger, Carsten},
  title         = {{MVTec AD} -- A Comprehensive Real-World Dataset for Unsupervised Anomaly Detection},
  booktitle     = {Proceedings of the IEEE/CVF Conference on Computer Vision and Pattern Recognition (CVPR)},
  pages         = {9592--9600},
  year          = {2019},
  doi           = {10.1109/CVPR.2019.00982}
}

@inproceedings{zou2022spot,
  author        = {Zou, Yang and Jeong, Jongheon and Pemula, Latha and Zhang, Dongqing and Dabeer, Onkar},
  title         = {{SPot-the-Difference} Self-Supervised Pre-Training for Anomaly Detection and Segmentation},
  booktitle     = {Computer Vision -- ECCV 2022},
  pages         = {392--408},
  year          = {2022},
  doi           = {10.1007/978-3-031-20056-4_23}
}

@inproceedings{jezek2021deep,
  author        = {Je{\v{z}}ek, {\v{S}}t{\v{e}}p{\'a}n and Jon{\'a}k, Martin and Burget, Radim and
             Dvo{\v{r}}{\'a}k, Pavel and Skot{\'a}k, Milo{\v{s}}},
  title         = {Deep Learning-Based Defect Detection of Metal Parts: Evaluating Current Methods in Complex Conditions},
  booktitle     = {Proceedings of the 13th International Congress on Ultra Modern Telecommunications and Control Systems and Workshops (ICUMT)},
  pages         = {66--71},
  year          = {2021},
  doi           = {10.1109/ICUMT54235.2021.9631567}
}

@article{liu2024survey,
  author        = {Liu, Jiaqi and Xie, Guoyang and Wang, Jinbao and Li, Shangnian and Wang, Chengjie and
             Zheng, Feng and Jin, Yaochu},
  title         = {Deep Industrial Image Anomaly Detection: A Survey},
  journal       = {Machine Intelligence Research},
  volume        = {21},
  number        = {1},
  pages         = {104--135},
  year          = {2024},
  doi           = {10.1007/s11633-023-1459-z}
}

@inproceedings{bergmann2020uninformed,
  author        = {Bergmann, Paul and Fauser, Michael and Sattlegger, David and Steger, Carsten},
  title         = {Uninformed Students: Student-Teacher Anomaly Detection with Discriminative Latent Embeddings},
  booktitle     = {Proceedings of the IEEE/CVF Conference on Computer Vision and Pattern Recognition (CVPR)},
  pages         = {4183--4192},
  year          = {2020},
  doi           = {10.1109/CVPR42600.2020.00424}
}

@inproceedings{lv2025oneforall,
  author        = {Lv, Wenxi and Su, Qinliang and Xu, Wenchao},
  title         = {One-for-All Few-Shot Anomaly Detection via Instance-Induced Prompt Learning},
  booktitle     = {International Conference on Learning Representations (ICLR)},
  year          = {2025},
  url           = {https://proceedings.iclr.cc/paper_files/paper/2025/hash/9f7f2f57d8eaf44b2f09020f64ff6d96-Abstract-Conference.html}
}

@article{tao2025kag,
  author        = {Tao, Fenfang and Xie, Guo-Sen and Zhao, Fang and Shu, Xiangbo},
  title         = {Kernel-Aware Graph Prompt Learning for Few-Shot Anomaly Detection},
  journal       = {Proceedings of the AAAI Conference on Artificial Intelligence},
  volume        = {39},
  number        = {7},
  pages         = {7347--7355},
  year          = {2025},
  doi           = {10.1609/aaai.v39i7.32790}
}

@article{perona1990scale,
  author        = {Perona, Pietro and Malik, Jitendra},
  title         = {Scale-Space and Edge Detection Using Anisotropic Diffusion},
  journal       = {IEEE Transactions on Pattern Analysis and Machine Intelligence},
  volume        = {12},
  number        = {7},
  pages         = {629--639},
  year          = {1990},
  doi           = {10.1109/34.56205}
}

@inproceedings{christoudias2008multi,
  author        = {Christoudias, C. Mario and Urtasun, Raquel and Darrell, Trevor},
  title         = {Multi-view Learning in the Presence of View Disagreement},
  booktitle     = {Proceedings of the Twenty-Fourth Conference on Uncertainty in Artificial Intelligence},
  pages         = {88--96},
  year          = {2008}
}

@inproceedings{lakshminarayanan2017simple,
  author        = {Lakshminarayanan, Balaji and Pritzel, Alexander and Blundell, Charles},
  title         = {Simple and Scalable Predictive Uncertainty Estimation using Deep Ensembles},
  booktitle     = {Advances in Neural Information Processing Systems (NeurIPS)},
  volume        = {30},
  pages         = {6402--6413},
  year          = {2017},
  url           = {https://proceedings.neurips.cc/paper/2017/hash/9ef2ed4b7fd2c810847ffa5fa85bce38-Abstract.html}
}

@article{simeoni2025dinov3,
  author        = {Sim{\'e}oni, Oriane and Vo, Huy V. and Seitzer, Maximilian and Baldassarre, Federico and
             Oquab, Maxime and Jose, Cijo and Khalidov, Vasil and Szafraniec, Marc and Yi, Seung Eun and
             Ramamonjisoa, Micha{\"e}l and Massa, Francisco and Haziza, Daniel and Wehrstedt, Luca and
             Wang, Jianyuan and Darcet, Timoth{\'e}e and Moutakanni, Th{\'e}o and Sentana, Leonel and
             Roberts, Claire and Vedaldi, Andrea and Tolan, Jamie and Brandt, John and Couprie, Camille and
             Mairal, Julien and J{\'e}gou, Herv{\'e} and Labatut, Patrick and Bojanowski, Piotr},
  title         = {{DINOv3}},
  journal       = {Transactions on Machine Learning Research},
  year          = {2026},
  month         = {May},
  eprint        = {2508.10104},
  archivePrefix = {arXiv},
  primaryClass  = {cs.CV}
}

@inproceedings{roth2022patchcore,
  author        = {Roth, Karsten and Pemula, Latha and Zepeda, Joaquin and Sch{\"o}lkopf, Bernhard and
             Brox, Thomas and Gehler, Peter},
  title         = {Towards Total Recall in Industrial Anomaly Detection},
  booktitle     = {Proceedings of the IEEE/CVF Conference on Computer Vision and Pattern Recognition (CVPR)},
  pages         = {14318--14328},
  year          = {2022},
  doi           = {10.1109/CVPR52688.2022.01392}
}

@inproceedings{xie2023pushing,
  author        = {Xie, Guoyang and Wang, Jinbao and Liu, Jiaqi and Jin, Yaochu and Zheng, Feng},
  title         = {Pushing the Limits of Fewshot Anomaly Detection in Industry Vision: {Graphcore}},
  booktitle     = {International Conference on Learning Representations (ICLR)},
  year          = {2023},
  url           = {https://openreview.net/forum?id=xzmqxHdZAwO}
}

@inproceedings{damm2025anomalydino,
  author        = {Damm, Simon and Laszkiewicz, Mike and Lederer, Johannes and Fischer, Asja},
  title         = {{AnomalyDINO}: Boosting Patch-Based Few-Shot Anomaly Detection with {DINOv2}},
  booktitle     = {Proceedings of the IEEE/CVF Winter Conference on Applications of Computer Vision (WACV)},
  pages         = {1319--1329},
  year          = {2025},
  doi           = {10.1109/WACV61041.2025.00136}
}

@inproceedings{luo2025inpformer,
  author        = {Luo, Wei and Cao, Yunkang and Yao, Haiming and Zhang, Xiaotian and Lou, Jianan and Cheng, Yuqi and
             Shen, Weiming and Yu, Wenyong},
  title         = {Exploring Intrinsic Normal Prototypes within a Single Image for Universal Anomaly Detection},
  booktitle     = {Proceedings of the IEEE/CVF Conference on Computer Vision and Pattern Recognition (CVPR)},
  pages         = {9974--9983},
  year          = {2025},
  doi           = {10.1109/CVPR52734.2025.00932}
}

@inproceedings{defard2021padim,
  author        = {Defard, Thomas and Setkov, Aleksandr and Loesch, Ang{\'e}lique and Audigier, Romaric},
  title         = {{PaDiM}: A Patch Distribution Modeling Framework for Anomaly Detection and Localization},
  booktitle     = {Pattern Recognition. ICPR International Workshops and Challenges},
  pages         = {475--489},
  year          = {2021},
  doi           = {10.1007/978-3-030-68799-1_35}
}

@inproceedings{huang2022registration,
  author        = {Huang, Chaoqin and Guan, Haoyan and Jiang, Aofan and Zhang, Ya and Spratling, Michael and
             Wang, Yan-Feng},
  title         = {Registration Based Few-Shot Anomaly Detection},
  booktitle     = {Computer Vision -- ECCV 2022},
  pages         = {303--319},
  year          = {2022},
  doi           = {10.1007/978-3-031-20053-3_18}
}

@inproceedings{fang2023fastrecon,
  author        = {Fang, Zheng and Wang, Xiaoyang and Li, Haocheng and Liu, Jiejie and Hu, Qiugui and Xiao, Jimin},
  title         = {{FastRecon}: Few-Shot Industrial Anomaly Detection via Fast Feature Reconstruction},
  booktitle     = {Proceedings of the IEEE/CVF International Conference on Computer Vision (ICCV)},
  pages         = {17481--17490},
  year          = {2023},
  doi           = {10.1109/ICCV51070.2023.01603}
}

@inproceedings{lendering2026subspacead,
  author        = {Lendering, Camile and Akdag, Erkut and Bondarev, Egor},
  title         = {{SubspaceAD}: Training-Free Few-Shot Anomaly Detection via Subspace Modeling},
  booktitle     = {Proceedings of the IEEE/CVF Conference on Computer Vision and Pattern Recognition (CVPR)},
  pages         = {28557--28566},
  year          = {2026}
}

@inproceedings{jeong2023winclip,
  author        = {Jeong, Jongheon and Zou, Yang and Kim, Taewan and Zhang, Dongqing and Ravichandran, Avinash and
             Dabeer, Onkar},
  title         = {{WinCLIP}: Zero-/Few-Shot Anomaly Classification and Segmentation},
  booktitle     = {Proceedings of the IEEE/CVF Conference on Computer Vision and Pattern Recognition (CVPR)},
  pages         = {19606--19616},
  year          = {2023}
}

@inproceedings{li2024promptad,
  author        = {Li, Xiaofan and Zhang, Zhizhong and Tan, Xin and Chen, Chengwei and Qu, Yanyun and Xie, Yuan and
             Ma, Lizhuang},
  title         = {{PromptAD}: Learning Prompts with only Normal Samples for Few-Shot Anomaly Detection},
  booktitle     = {Proceedings of the IEEE/CVF Conference on Computer Vision and Pattern Recognition (CVPR)},
  pages         = {16838--16848},
  year          = {2024},
  doi           = {10.1109/CVPR52733.2024.01594}
}

@inproceedings{jose2025dinotxt,
  author        = {Jose, Cijo and Moutakanni, Th{\'e}o and Kang, Dahyun and Baldassarre, Federico and
             Darcet, Timoth{\'e}e and Xu, Hu and Li, Daniel and Szafraniec, Marc and
             Ramamonjisoa, Micha{\"e}l and Oquab, Maxime and Sim{\'e}oni, Oriane and Vo, Huy V. and
             Labatut, Patrick and Bojanowski, Piotr},
  title         = {{DINOv2} Meets Text: A Unified Framework for Image- and Pixel-Level Vision-Language Alignment},
  booktitle     = {Proceedings of the IEEE/CVF Conference on Computer Vision and Pattern Recognition (CVPR)},
  pages         = {24905--24916},
  year          = {2025},
  doi           = {10.1109/CVPR52734.2025.02319}
}

@article{zheng2026disagreement,
  author        = {Zheng, Xiao and Li, Miaomiao and Tang, Chuan and Wang, Jun and Guan, Renxiang and Tang, Chang and
             Zhu, En and Liu, Xinwang},
  title         = {Disagreement-Aware Multi-View Clustering with Permutation-Aligned Anchor Graphs},
  journal       = {IEEE Transactions on Circuits and Systems for Video Technology},
  year          = {2026},
  doi           = {10.1109/TCSVT.2026.3722550}
}

@article{han2023trusted,
  author        = {Han, Zongbo and Zhang, Changqing and Fu, Huazhu and Zhou, Joey Tianyi},
  title         = {Trusted Multi-View Classification With Dynamic Evidential Fusion},
  journal       = {IEEE Transactions on Pattern Analysis and Machine Intelligence},
  volume        = {45},
  number        = {2},
  pages         = {2551--2566},
  year          = {2023},
  doi           = {10.1109/TPAMI.2022.3171983}
}

@inproceedings{bae2023pni,
  author        = {Bae, Jaehyeok and Lee, Jae-Han and Kim, Seyun},
  title         = {{PNI}: Industrial Anomaly Detection using Position and Neighborhood Information},
  booktitle     = {Proceedings of the IEEE/CVF International Conference on Computer Vision (ICCV)},
  pages         = {6373--6383},
  year          = {2023},
  doi           = {10.1109/ICCV51070.2023.00586}
}

@inproceedings{zhai2026foundad,
  author        = {Zhai, Guangyao and Zhou, Yue and Deng, Xinyan and Heckler-Kram, Lars and Navab, Nassir and
             Busam, Benjamin},
  title         = {Foundation Visual Encoders Are Secretly Few-Shot Anomaly Detectors},
  booktitle     = {International Conference on Learning Representations (ICLR)},
  year          = {2026},
  url           = {https://proceedings.iclr.cc/paper_files/paper/2026/hash/9e47a0bc530cc88b09b7670d2c130a29-Abstract-Conference.html}
}

@article{cohen2020sub,
  author        = {Cohen, Niv and Hoshen, Yedid},
  title         = {Sub-image anomaly detection with deep pyramid correspondences},
  journal       = {arXiv preprint arXiv:2005.02357},
  year          = {2020},
  url           = {https://arxiv.org/abs/2005.02357}
}

@inproceedings{gudovskiy2022cflow,
  author        = {Gudovskiy, Denis and Ishizaka, Shun and Kozuka, Kazuki},
  title         = {{CFLOW-AD}: Real-Time Unsupervised Anomaly Detection with Localization via Conditional Normalizing Flows},
  booktitle     = {Proceedings of the IEEE/CVF Winter Conference on Applications of Computer Vision (WACV)},
  pages         = {98--107},
  year          = {2022}
}

@inproceedings{li2024fade,
  author        = {Li, Yuanwei and Ivanova, Elizaveta and Bruveris, Martins},
  title         = {{FADE}: Few-shot/zero-shot Anomaly Detection Engine using Large Vision-Language Model},
  booktitle     = {Proceedings of the British Machine Vision Conference (BMVC)},
  year          = {2024},
  url           = {https://bmvc2024.org/proceedings/597/}
}

@inproceedings{zhang2024realnet,
  author        = {Zhang, Ximiao and Xu, Min and Zhou, Xiuzhuang},
  title         = {{RealNet}: A Feature Selection Network with Realistic Synthetic Anomaly for Anomaly Detection},
  booktitle     = {Proceedings of the IEEE/CVF Conference on Computer Vision and Pattern Recognition (CVPR)},
  pages         = {16699--16708},
  year          = {2024},
  doi           = {10.1109/CVPR52733.2024.01580}
}

@inproceedings{seo2026anoco,
  author        = {Seo, Jungwook and Kim, Minjeong and Lee, Younkwan and Shin, Seungho and Baik, Sungyong},
  title         = {Anomaly as Non-Conformity via Training-Free Graph Laplacian Energy Minimization},
  booktitle     = {Proceedings of the IEEE/CVF Conference on Computer Vision and Pattern Recognition (CVPR)},
  pages         = {21336--21345},
  year          = {2026}
}

@article{bindel2015how,
  author        = {Bindel, David and Kleinberg, Jon and Oren, Sigal},
  title         = {How bad is forming your own opinion?},
  journal       = {Games and Economic Behavior},
  volume        = {92},
  pages         = {248--265},
  year          = {2015},
  doi           = {10.1016/j.geb.2014.06.004}
}
}


\end{document}